\documentclass{article}
\usepackage[T1]{fontenc}
\usepackage{microtype,graphicx,booktabs,amsmath,amssymb,xcolor}

\usepackage{hyperref}
\newcommand{\ms}[2]{\mbox{#1\kern.12em{\scriptsize$\pm$#2}}}
\newcommand{\bs}[2]{\mbox{\textbf{#1}\kern.12em{\scriptsize$\pm$#2}}}
\usepackage[preprint]{icml2026}
\usepackage{flushend}
\makeatletter
\ifdefined\ispreprint\renewcommand{\Notice@String}{}\fi
\makeatother
\newcommand{\best}[1]{\textbf{#1}}
\hypersetup{pdfsubject={Research manuscript on action selection in joint-embedding control},colorlinks=true,linkcolor=teal,citecolor=teal,urlcolor=teal}

\renewcommand{\arraystretch}{1.04}

\newcommand{\figfile}[1]{\includegraphics[width=\linewidth]{figures/#1.pdf}}

\icmltitlerunning{Rank-JEPA: Relative Action Scoring with Latent Prediction Differences}
\begin{document}
\twocolumn[
\icmltitle{Rank-JEPA: Relative Action Scoring\texorpdfstring{\\}{ }with Latent Prediction Differences}
\icmlsetsymbol{cor}{\ensuremath{\dagger}}
\begin{icmlauthorlist}
\icmlauthor{Ling Chen}{gml,szu}
\icmlauthor{Junhao Chen}{gml,szu}
\icmlauthor{Zhen Tian}{gml,cor}
\end{icmlauthorlist}
\icmlaffiliation{gml}{Guangdong Laboratory of Artificial Intelligence and Digital Economy (SZ)\hspace{0.6em}}
\icmlaffiliation{szu}{Shenzhen University}
\icmlcorrespondingauthor{Zhen Tian}{tianzhen@gml.ac.cn}
\vskip 0.14in
]
% The unnumbered author note has no target for a footnote hyperlink.
\begin{NoHyper}\printAffiliationsAndNotice{}\end{NoHyper}
\begin{abstract}
A world model can predict two grasps more accurately and still switch its preference to the one that misses. In joint-embedding predictive architectures (JEPAs), prediction error measures agreement with each action's outcome. Goal-based selection depends on the cost gap. Rank-JEPA scores changes in commands and predicted states relative to a policy proposal, using rollouts from a common start. On grasp pairs where H-JEPA reversed a correct ranking as both forecasts improved, Rank-JEPA ranked 77.8\% correctly from the initial image, versus 67.3\% for goal distance on the same forecasts. On Cube Hard, Rank-JEPA completed 90.0\% of trials by step 30, ahead of the proposal policy (84.0\%) and goal distance (64.7\%). By step 50 the proposal policy led at 95.3\%, followed by Rank-JEPA at 90.7\% and goal distance at 74.7\%. Across 40 LIBERO tasks, reranking gained 0.88 percentage points over the proposal policy, including 3.93 on LIBERO-Object.
\end{abstract}

\section{Introduction}
A robot closes its fingers and lifts its hand to within 16\,mm of the demonstrated position. The cube stays on the table. A second grasp moves the cube to the goal even though the hand finishes farther away. As the robot approaches, its world model predicts both outcomes more accurately. Which grasp does it choose?

\begin{figure}[t]
\centering\figfile{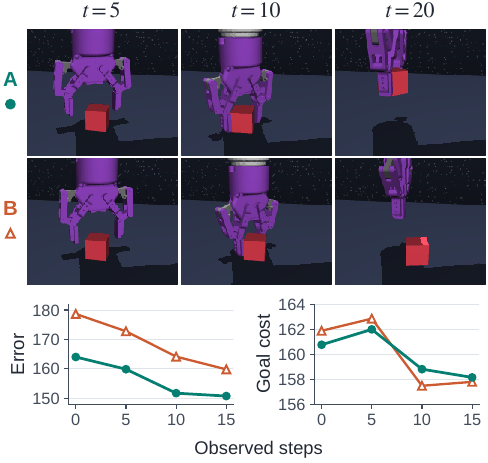}
\caption{\textbf{The closer hand misses the cube.} A leaves the cube 25\,mm from its target, B 83\,mm. Base JEPA always predicts step 20. Observing the approach reduces both errors but gives B the lower goal cost. Both $y$-axes use units of $10^{-3}$.}
\label{fig:grasp}
\end{figure}

In Figure~\ref{fig:grasp}, the preference switches from the successful grasp to the miss. A joint-embedding predictive architecture (JEPA) predicts future observations in feature space~\citep{assran2023ijepa,bardes2024vjepa}. Its prediction loss compares each forecast with the outcome of that action. A planner compares all forecasts to one goal~\citep{assran2025vjepa2,zhou2025dinowm}. The cost of the miss can fall faster, reversing the order.

We study this mismatch by holding the model, actions and outcomes fixed while varying how much of each approach the model observes. We then ask whether a different scoring rule can recover the successful grasp from the same actions.

\begin{figure*}[!t]
\centering\figfile{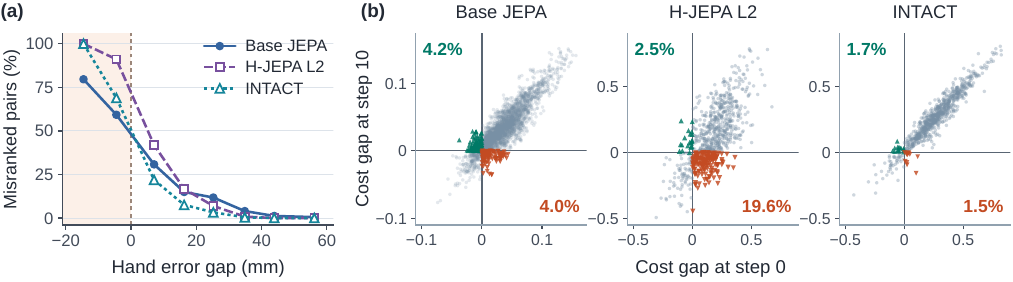}
\caption{\textbf{Better forecasts can reverse a correct ranking.} (a) We subtract hand error on the successful grasp from that on the miss. In the shaded region, the miss places the hand closer to its target. Points give misranking rates at bin medians. (b) Both forecasts improve for every pair shown. A positive cost gap favors success. Orange triangles mark correct rankings that turn wrong, green triangles the reverse. Gray dots retain their order. Panel totals are 2,593 (three fits), 750 and 802. L2 denotes level two.}
\label{fig:motivation}
\end{figure*}

Rank-JEPA uses the policy's own proposal as a reference. For each alternative, it compares the change in commands with the change in the predicted state. We execute alternatives from the same start and learn which differences predict a change in task completion. A proposal remains the default unless a competing action scores higher after accounting for disagreement among scoring heads.

We isolate the effect of scoring on 9,600 executed branches, then let each controller replan. On Cube Hard, Rank-JEPA preserved 32 of the 36 successes that goal distance lost relative to the proposal by step 30. Adding prediction differences improved the net count by 63 correct comparisons. Sets with the same top action accounted for 54 of these gains.

\section{When Does Goal Distance Fail?}
\label{sec:replay}
In Figure~\ref{fig:grasp}, B places the hand closer to its target (15.6 vs.\ 27.2\,mm), while A places the cube closer (25.1 vs.\ 82.9\,mm).

\paragraph{A controlled grasp comparison.}
On OGBench single-cube pickup (Cube Hard)~\citep{park2024ogbench,li2026warp}, we varied horizontal motion and gripper timing to obtain seven ten-step approaches at each of 50 starts. We executed each approach with two ten-step lifts, one recorded and one perturbed laterally. The demonstration supplied the goal at step 20. A grasp succeeded if the cube finished within 4\,cm of its target.

The 700 trajectories yielded 1,172 success--failure pairs matched by start and lift. In 63 pairs across 30 starts, the hand finished closer to its demonstrated position on the failed grasp. We identified these \emph{conflicts} from measured positions alone.

We scored the same commands by mean absolute distance to the goal in each model's feature space. Base JEPA uses a frozen V-JEPA~2.1 encoder~\citep{murlabadia2026vjepa} and three predictors trained on 2,048 demonstrations. H-JEPA (level 2) and INTACT each supplied one set of forecasts~\citep{zhang2026hjepa,sun2026intact}. This test isolates the distance rule from each model's search procedure.

\paragraph{When the hand and object disagree.}
Across models the error rate rose from 4.2--9.5\% on the 1,109 aligned pairs to 65.1--93.7\% on conflicts (Figure~\ref{fig:motivation}a). H-JEPA misranked 59 conflicts. In 31 of them, a third grasp ranked first and succeeded, hiding the error in the overall success rate.

\paragraph{Separating forecasting from scoring.}
Replacing each forecast with the encoded image of its actual endpoint corrected 53 of the 59 H-JEPA errors. For INTACT, 33 of 49 errors persisted, as did 108 of 123 for Base JEPA across three fits. In these cases, even the measured endpoint favored the miss under the same distance rule.

\paragraph{How a ranking reverses.}
Let $z_i$ be the encoded endpoint of action $i$, $\hat z_i$ its forecast and $g$ the encoded goal. Prediction error is $E_i=d(\hat z_i,z_i)$. The forecast and observed goal costs are $C_i=d(\hat z_i,g)$ and $T_i=d(z_i,g)$. With $b_i=C_i-T_i$, the planner prefers success $s$ to failure $f$ when the following gap is positive.
\begin{equation}
 C_f-C_s=(T_f-T_s)+(b_f-b_s).
 \label{eq:gap}
\end{equation}
By the triangle inequality, $|b_i|\leq E_i$. In Eq.~\eqref{eq:gap}, $T_f-T_s>E_f+E_s$ ensures a correct ranking. For smaller margins, reducing both errors can still reverse the order. In Figure~\ref{fig:grasp}, the errors fell by 7.5\% and 8.1\%, while the cost gap changed from $+0.00112$ to $-0.00133$.

\paragraph{How often does this happen?}
We compared forecasts of the same endpoint from the start and from the observed state at step ten. Both forecasts improved on 750 H-JEPA pairs (Figure~\ref{fig:motivation}b). Of these, 147 flipped from correct to incorrect (19.6\%) and 19 went the other way (2.5\%). The two counts nearly balanced for Base JEPA (103 and 110 in 2,593 comparisons) and INTACT (12 and 14 in 802).

Across the 100 sets of seven approaches, H-JEPA's mean prediction error fell by 13.7\%, while successful first choices fell from 88 to 71. It gained two successes and lost 19. Base JEPA stayed at 93\% and INTACT rose from 96\% to 97\%. The frequency of reversals and their effects on the first choice depend on the model.

\section{Related Work}
\paragraph{Prediction and control.}
Prediction and control can favor different representations~\citep{lambert2020objective,grimm2020value}. Planners use rewards~\citep{hansen2022tdmpc,hansen2024tdmpc2}, goal distances~\citep{assran2025vjepa2,maes2026lewm}, or intermediate goals~\citep{zhang2026hjepa}. RS-JEPA models how a lower level executes a subgoal~\citep{he2026rsjepa}. WARP-JEPA studies plans with low cost that fail under execution~\citep{li2026warp}.

Recent work asks whether features encode physical variables~\citep{yan2026psg}, whether distances track progress~\citep{wang2026decision} and how often planners choose correctly~\citep{zhang2026select}. \citet{lu2026plans} compare checkpoints. We track the same pair of actions at a fixed checkpoint as more of the approach becomes visible.

\paragraph{Differences between futures.}
Do-JEPA varies one action while fixing the later commands~\citep{resani2026do}. Fork-JEPA learns differences between the resulting features~\citep{wu2026fork}. On Cube ($k=5$, Table~S10), Kendall's $\tau$ rises from 0.352 to 0.519 for the latent goal and changes from 0.078 to 0.051 for physical progress. We subtract the frozen predictor's forecast for the policy proposal from each candidate forecast. A separate head uses this difference and the command change to rank actions by task outcome.

\paragraph{Scoring policy proposals.}
INTACT executes or refines a proposal~\citep{sun2026intact}. CriticJEPA evaluates proposals with a world model~\citep{liu2026critic}, and V-GPS uses an offline value function~\citep{nakamoto2025vgps}. D-JEPA adapts the predictor and learns a relational correction to candidate costs~\citep{liu2026djepa}. We adopt its relational loss on Cube. Our predictor stays fixed as the head learns proposal-relative scores.

\paragraph{Predictive policies.}
JEPA-WAM shares a predictor between modeling and control~\citep{lin2026jepawam}. V-JEPA Policy trains a predictor alongside a flow-matching action expert~\citep{zhang2026vjepapolicy}. ThinkWAM updates actions using revised predictions~\citep{tang2026thinkwam}. A fixed proposal policy lets us compare scores on identical actions.

\section{Method}
\begin{figure*}[!t]
\centering\figfile{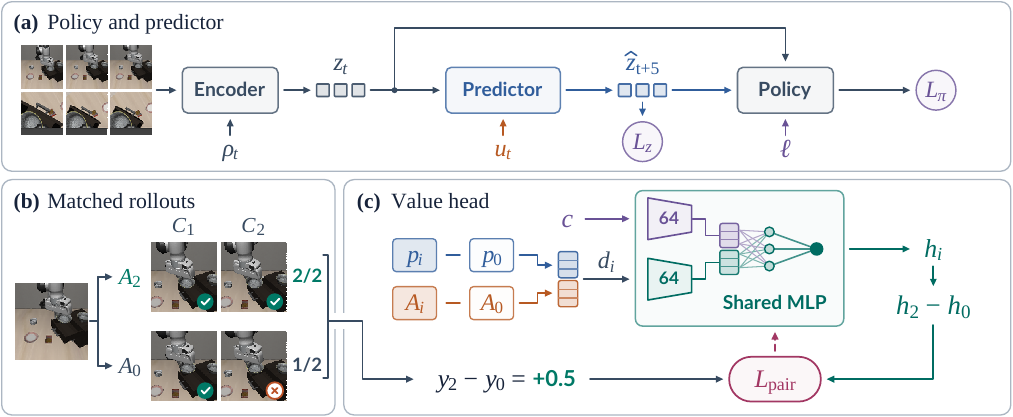}
\caption{\textbf{Training Rank-JEPA on LIBERO.} (a) After policy training, we freeze all three modules. Each candidate $A_i$ replaces $u_t$ to give a forecast $p_i=\hat z_{t+5}$. (b) We show two of four actions under shared continuations. (c) The head compares each action and forecast with the proposal. We match $h_2-h_0$ to the observed gap of $0.5$. All six pairs update only the head (dashed arrow).}
\label{fig:method}
\end{figure*}

\subsection{Action-Conditioned Prediction}
Given state $z_t$ and a goal, the policy proposes a chunk $A_0$. For each chunk $A_i$, including $A_0$, we forecast its endpoint $p_i=F(z_t,A_i)$. We train the policy and predictor on demonstrations, then freeze them and the encoder. Figure~\ref{fig:method} shows this for LIBERO.

\paragraph{Language goals.}
A shared DINOv2-Small encoder maps each external and wrist view to a $10\times10$ patch grid~\citep{oquab2024dinov2}. Sixteen attention maps each pool 14 appearance channels and two coordinates. Two 256-dimensional vectors and eight proprioceptive readings $\rho_t$ form $x_t$. A residual network updates vision from $x_t$, $x_t-x_{t-1}$ and $x_t-x_{t-5}$.

Given the resulting $z_t$ and instruction $\ell$, the policy predicts five commands~\citep{zhao2023act}, each with six motion coordinates, their scales and a gripper command. The predictor adds an action-conditioned residual to $z_t$. Each three-chunk window supplies two one-chunk predictions and one two-chunk rollout using demonstrated commands. We stop gradients through target states. Imitation from predicted states also trains the predictor to support the next action.

With unit weight on imitation from observations, we weight visual and proprioceptive smooth $L_1$ losses by 0.5 and 0.15, imitation from forecasts by 0.5 and Gaussian negative log likelihood by 0.025. Imitation combines smooth $L_1$ motion loss and gripper cross-entropy weighted by 0.25.

\paragraph{Visual goals.}
On Cube and the navigation tasks an encoded goal replaces the instruction. Cube uses an H-JEPA visual backbone, images five steps apart and five past commands. At reset we repeat the image and zero past commands. Cube and FourRoom sample the first five steps and predict the next five from the forecast. TwoRoom rolls out five blocks using Fourier features of positions read from RGB.

\subsection{Matched Continuations}
Changing only the lift changed the outcome of 26 of the 350 approaches in Section~\ref{sec:replay}. We compare approaches from the same state under matched subsequent commands. This holds the lift fixed even when one approach changes the contact point.

For LIBERO we save four decision points per rollout, favoring up to two gripper transitions. We perturb the proposal's motion channels at 0.25, 0.55 and 0.90 training standard deviations and keep the gripper sequence fixed. Replaying the prefix must restore the state within~$10^{-5}$.

Let $S(s,A,C)$ indicate success after chunk $A$ from state $s$ followed by continuation $C$. We replay the recorded lift on Cube, the demonstration suffix on FourRoom and the remaining Direct commands on LIBERO. For a second continuation, we scale up to ten subsequent motion commands by 0.85 or 1.15, drawn once per start, keeping gripper commands fixed.

The completion rate across $M$ matched continuations is
\begin{equation}
 y_i=M^{-1}\sum_{m=1}^M S(s,A_i,C_m).
 \label{eq:target}
\end{equation}
In Figure~\ref{fig:method}b, Eq.~\eqref{eq:target} gives $y_0=1/2$ and $y_2=1$. TwoRoom uses one feedback continuation instead. Direct observes each successor and chooses the next 25 commands.

\subsection{Relative Action Scores}
We concatenate the prediction difference $\Delta p_i=p_i-p_0$ and command difference $A_i-A_0$ into $d_i$. On LIBERO these supply 520 and 35 channels. We divide by each channel's training RMS, floored at $10^{-3}$. The 736-dimensional context $c$ encodes $p_0$, the instruction $\ell$ and the remaining time fraction $b_t$.

The head projects $c$ and $d_i$ to 64 channels each, concatenates them and uses 48 hidden units to produce $h_i$. Relative to $A_0$, the score is
\begin{equation}
 r_i=h_i-h_0=h(c,d_i)-h(c,0).
 \label{eq:score}
\end{equation}
Differencing inputs before the nonlinear layers lets the head compare the effect of a change in commands with the policy's expected outcome. Subtracting the output $h_0$ sets the proposal score to zero and preserves the order within each head.

\paragraph{Predicting differences in success.}
We fit all $K(K-1)/2$ pairs of candidates, including ties,
\begin{equation}
 \mathcal L_{\mathrm{pair}}=\frac{2}{K(K-1)}\sum_{i>j}
 \big[(r_i-r_j)-(y_i-y_j)\big]^2.
 \label{eq:fit}
\end{equation}
If $r_2-r_0<1/2$, the pair in Figure~\ref{fig:method}c contributes a negative gradient to $h_2$ and an equal positive gradient to $h_0$. For $e_i=r_i-y_i$, the loss is $2\sum_i(e_i-\bar e)^2/(K-1)$. Shared errors cancel. If all actions fail, scores should agree.

\paragraph{Ranking within each continuation.}
Two grasps can tie on $y_i$ while succeeding under different lifts. We train on each Cube lift with the relational loss of~\citet{liu2026djepa}.

We bound scores with $0.2\tanh(h_i)$ before centering. For lifts with both outcomes we minimize the negative log softmax mass of successes. A logistic term compares the top two actions when their outcomes differ. Otherwise it compares all success--failure pairs. We use temperature 0.05, margin 0.02, pair weight 0.25 and weight 0.1 on mean squared outputs. We compare this \emph{set training} with Eq.~\eqref{eq:fit} on both Cube and LIBERO.

\begin{figure*}[!t]
\centering\figfile{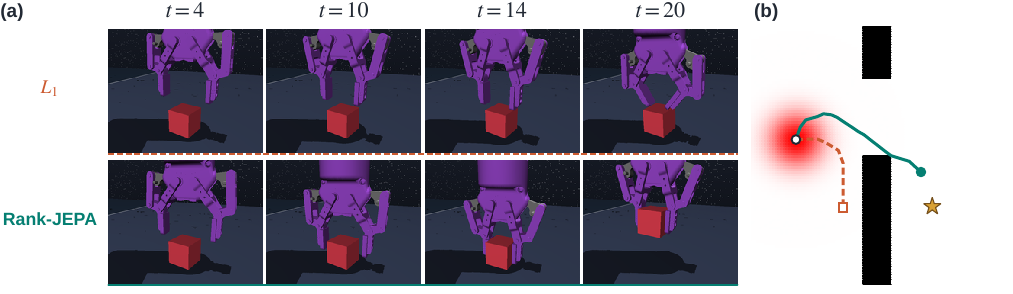}
\caption{\textbf{Two choices from the same start.} (a) Direct takes over at step ten on both Cube trajectories. (b) Goal distance stops short of the wall (dashed). Rank-JEPA enters the goal region at step 19 (solid).}
\label{fig:transfer}
\end{figure*}
\begin{table*}[!t]
\centering
\begin{minipage}{.66\linewidth}\centering\small\setlength{\tabcolsep}{3pt}
\caption{\textbf{Ranking eight shared actions} (\%). Pair is accuracy on success--failure pairs. Top-1 is success after one choice followed by Direct (Cube, 30 steps).}
\label{tab:first}
\begin{tabular*}{\linewidth}{@{\extracolsep{\fill}}lrrrrrr@{}}
\toprule
&\multicolumn{2}{c}{Cube Hard}&\multicolumn{2}{c}{TwoRoom}&\multicolumn{2}{c}{FourRoom}\\
\cmidrule(lr){2-3}\cmidrule(lr){4-5}\cmidrule(l){6-7}
Scoring rule & Pair & Top-1 & Pair & Top-1 & Pair & Top-1\\
\midrule
Goal $L_1$ &57.5&66.7&76.3&97.0&\best{89.1}&\best{98.0}\\
LeWM &75.6&76.2&87.1&97.8&50.8&96.2\\
H-JEPA (level 2) &49.9&67.3&93.0&97.8&35.0&94.4\\
INTACT &37.4&61.8&95.0&\best{97.9}&80.2&97.1\\
\midrule
Rank-JEPA &\best{83.2}&\best{90.7}&\best{95.4}&97.4&83.2&97.3\\
\bottomrule
\end{tabular*}
\end{minipage}
\end{table*}

\subsection{Closed-Loop Inference}
Direct executes $A_0$. Rank-JEPA adds seven alternatives with temporally correlated noise. Five heads trained on bootstrap samples of trajectories score all eight~\citep{lakshminarayanan2017ensembles}. With mean $\bar r_i$ and sample standard deviation $s_i$ across heads, we select
\begin{equation}
 q_i=\bar r_i-s_i,\qquad i^*=\arg\max_{0\leq i\leq 7} q_i.
 \label{eq:choice}
\end{equation}
By Eq.~\eqref{eq:score}, $q_0=0$. We break ties in favor of $A_0$ and switch only if an alternative scores above zero. Computing $s_i$ on differences discounts disagreement about the benefit of switching. We use eight candidates, five heads and a unit disagreement penalty on all tasks. We replan after each chunk without simulator resets.

On LIBERO, the policy supplies a mean $\mu$ and scale $\sigma$ for each motion coordinate. We sample $\mu+0.5\sigma\odot L\epsilon$ with independent standard Gaussian noise per control and $(LL^\top)_{uv}=0.92\exp[-(u-v)^2/32]+0.08\mathbb{I}[u=v]$. We clip motion commands and keep the gripper sequence fixed.

\section{Experiments}
We revisit the grasps in Section~\ref{sec:replay}, then measure how rankings affect the first action and final outcome. The metrics in Table~\ref{tab:first} can diverge. Only nine FourRoom sets contain both outcomes, compared with 113 on Cube.

\subsection{Revisiting the Grasp Errors}
Figure~\ref{fig:grasp} predicts step 20 given the approach and lift. Here we withhold the lift and score all seven approaches at step ten from the initial image, goal and approach commands. The policy mean served only as the reference in Eq.~\eqref{eq:score}. We compared Eq.~\eqref{eq:choice} with $L_1$ goal distance on the same ten-step forecasts.

Rank-JEPA preferred A in Figure~\ref{fig:grasp} in two of three fits. Distance favored B in all three. On the 63 conflicts, Rank-JEPA ranked the successful approach higher in 118 of 189 comparisons across fits, versus 92 for distance (62.4\% vs.\ 48.7\%).

The second test used the 147 pairs on which H-JEPA reversed a correct ranking as both forecasts improved. Rank-JEPA ranked 343 of 441 comparisons correctly, versus 297 for distance (77.8\% vs.\ 67.3\%). Just three pairs overlapped with the conflicts. Excluding them left the same gain of 46 correct comparisons (340 vs.\ 294 of 432). Table~\ref{tab:components} isolates the effect of the prediction difference.

\subsection{Selection from a Fixed Candidate Set}
We executed eight actions for each of 1,200 sets and let Direct continue from each successor. All scorers in Table~\ref{tab:first} use these 9,600 outcomes. We averaged metrics after ranking with each external checkpoint (three per method, one for LeWM on TwoRoom). H-JEPA projects predictions into its upper feature space. On Cube, goal distance predicts ten additional steps to match the 20-step goal. 

\begin{figure*}[!t]
\centering\figfile{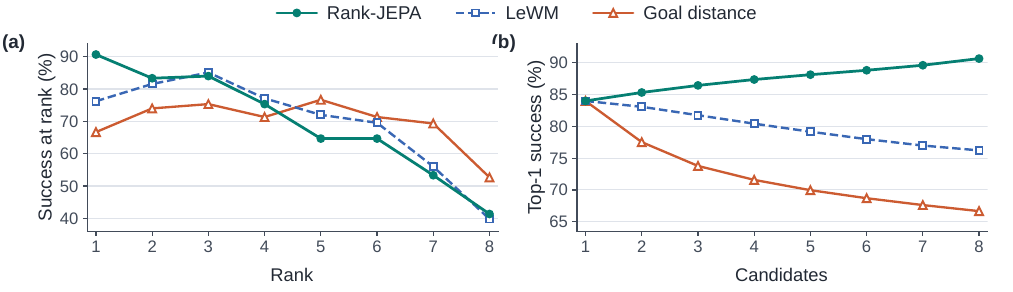}
\caption{\textbf{Candidate ranking on Cube Hard.} (a) Success at each rank. Rank one gives Top-1 in Table~\ref{tab:first}. (b) Top-1 as the candidate set grows. We average over all subsets of each size that include the proposal, keeping the measured outcomes fixed.}
\label{fig:choice}
\end{figure*}
\begin{table*}[!t]
\centering\small\setlength{\tabcolsep}{2.0pt}
\begin{minipage}[t]{.508\linewidth}\centering
\caption{\textbf{Closed-loop success} (\%). Three runs, mean $\pm$ SD (Cube, 30 steps). $^\dagger$Published mean $\pm$ SE at original budgets. The last three rows share one policy.}
\label{tab:control}
\renewcommand{\arraystretch}{1.21}\begin{tabular*}{\linewidth}{@{\extracolsep{\fill}}lrrr@{\hspace{4pt}}}
\toprule
Controller & Cube Hard & TwoRoom & FourRoom\\
\midrule
LeWM &\ms{32.0}{6.1}\rlap{$^{\dagger}$}&\ms{82.7}{0.9}&\ms{40.7}{6.8}\rlap{$^{\dagger}$}\\
H-JEPA (level 2) &\ms{47.3}{2.7}\rlap{$^{\dagger}$}&\ms{86.8}{0.8}&\ms{81.3}{6.7}\rlap{$^{\dagger}$}\\
WARP-JEPA (MM) &\ms{80.7}{2.9}\rlap{$^{\dagger}$}&\ms{94.4}{2.3}&\ms{92.0}{1.2}\rlap{$^{\dagger}$}\\
INTACT Guarded &\ms{62.0}{14.0}&\ms{97.8}{1.8}&\ms{93.3}{1.2}\\
\midrule
Direct & \ms{84.0}{17.1} & \ms{96.2}{0.2} & \bs{97.3}{4.6}\\
Goal $L_1$ & \ms{64.7}{13.0} & \ms{97.3}{0.9} & \ms{96.7}{4.2}\\
Rank-JEPA &\bs{90.0}{7.2}&\bs{98.1}{0.2}&\ms{96.7}{4.2}\\
\bottomrule
\end{tabular*}

\end{minipage}\hfill
\begin{minipage}[t]{.458\linewidth}\centering
\caption{\textbf{Changes from Direct.} W/L counts failures recovered and successes lost. Net is the difference. Cube rows give the cutoff in steps.}
\label{tab:ablation}
\renewcommand{\arraystretch}{.99}\begin{tabular*}{\linewidth}{@{\extracolsep{\fill}}llrrrr@{}}
\toprule
& &\multicolumn{2}{c}{First only}&\multicolumn{2}{c}{Replan}\\
\cmidrule(lr){3-4}\cmidrule(l){5-6}
Task & Rule & W/L & Net & W/L & Net\\
\midrule
Cube 30 & Goal $L_1$ & $7/33$ & $-26$ & $7/36$ & $-29$\\
& Rank-JEPA & $16/6$ & \best{+10} & $16/7$ & \best{+9}\\
Cube 50 & Goal $L_1$ & $1/29$ & $-28$ & $2/33$ & $-31$\\
& Rank-JEPA & $5/10$ & $\mathbf{-5}$ & $5/12$ & $\mathbf{-7}$\\
TwoRoom & Goal $L_1$ & $12/5$ & $+7$ & $16/6$ & $+10$\\
& Rank-JEPA & $11/0$ & \best{+11} & $17/0$ & \best{+17}\\
FourRoom & Goal $L_1$ & $1/0$ & \best{+1} & $1/2$ & $\mathbf{-1}$\\
& Rank-JEPA & $0/0$ & $0$ & $1/2$ & $\mathbf{-1}$\\
\bottomrule
\end{tabular*}
\end{minipage}
\end{table*}

\paragraph{Where the gains come from.}
A successful action was available in 146 of 150 Cube sets. Goal distance found 100 and Rank-JEPA found 136, a 24.0-point gain (95\% interval $[16.0,32.7]$). Rank-JEPA recovered 37 misses and lost one success. Direct also succeeded on 28 of the 37. In three of those 28 cases Rank-JEPA retained the proposal. In the other 25 it found another successful action.

In Figure~\ref{fig:transfer}a the failed grasp cost less than the successful one (0.1101 vs.\ 0.1225). In TwoRoom the lower-cost path stopped before the wall (Figure~\ref{fig:transfer}b).

\paragraph{Which comparisons matter?}
A set with $s$ successes contributes $s(8-s)$ pairs but only one first choice. LeWM succeeded more often at rank three than one (85.1\% vs.\ 76.2\%). Rank-JEPA peaked at rank one (90.7\%, Figure~\ref{fig:choice}a). Rank-JEPA gained 7.6 points in Pair and 14.4 in Top-1 $[8.0,21.3]$ over LeWM (136/150 vs.\ 343/450 across checkpoints).

Adding seven alternatives to the proposal (84.0\%) lowered Top-1 by 17.3 points for distance and raised it by 6.7 for Rank-JEPA (Figure~\ref{fig:choice}b).

\subsection{Closed-Loop Control}
\paragraph{Protocol.}
Cube and FourRoom used 50 starts per fit and ten-step chunks. We evaluated Cube at 30 and 50 steps. FourRoom required two crossings past a distractor (goal offset 75, budget 210). TwoRoom used two 25-step chunks for 300 draws from 295 held-out episodes per fit (offset 25). After the first choice, each policy generates its own candidates.

\begin{figure*}[!t]
\centering\figfile{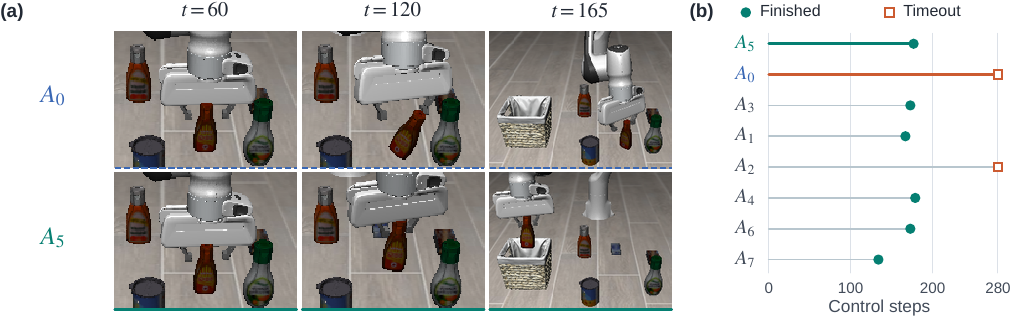}
\caption{\textbf{One decision on LIBERO-Object.} (a) After 55 identical steps, we change five motion commands, keep the gripper sequence fixed and return control to Direct. The proposal $A_0$ times out at step 280. The selected action $A_5$ puts the sauce in the basket at step 177. (b) The eight candidates appear in descending score order. Six succeed. The fastest branch ranks last.}
\label{fig:manip}
\end{figure*}
\begin{table*}[!t]
\centering\small\setlength{\tabcolsep}{2pt}
\caption{\textbf{Scorer ablations on Cube Hard and LIBERO.} Entries are percentages. Conflict and Flip use the grasps in Section~5.1. Pair measures accuracy on success--failure pairs. LIBERO has 120 such pairs involving $A_0$ and 332 between alternatives. Top-1 measures success after one choice followed by Direct. Mixed uses only the 42 LIBERO sets with both outcomes. Closed reports 30-step success with replanning (mean $\pm$ SD).}
\label{tab:components}
\begin{tabular*}{\linewidth}{@{\extracolsep{\fill}}lrrrrrrrrrr@{}}
\toprule
&\multicolumn{5}{c}{Cube Hard}&\multicolumn{5}{c}{LIBERO}\\
\cmidrule(lr){2-6}\cmidrule(l){7-11}
Supervision & Conflict & Flip & Pair & Top-1 & Closed & vs.\ $A_0$ & Alt.\ pairs & Pair & Mixed & Top-1\\
\midrule
Absolute & 59.3 & \best{81.2} & 71.8 & 87.3 & \ms{87.3}{7.0} & 46.7 & 41.3 & 42.7 & 57.1 & 89.4 \\
Proposal only & 58.7 & 73.0 & 72.3 & 86.7 & \ms{86.7}{7.0} & 50.8 & 44.6 & 46.2 & 59.5 & 89.6 \\
\midrule
All pairs & 61.4 & 74.4 & 74.9 & 87.3 & \ms{88.0}{6.9} & 55.0 & 44.9 & 47.6 & \best{66.7} & \best{90.2} \\
\quad w/o $\Delta p$ & 47.1 & 42.9 & 68.6 & 79.3 & \ms{80.7}{8.1} & 49.2 & 46.7 & 47.3 & 59.5 & 89.6 \\
\quad w/o forecasts & 49.2 & 51.2 & 72.8 & 80.0 & \ms{80.7}{10.1} & \best{56.7} & 49.4 & \best{51.3} & 61.9 & 89.8 \\
\midrule
Set + pair & \best{62.4} & 77.8 & \best{83.2} & 90.7 & \bs{90.0}{7.2} & 50.0 & 46.7 & 47.6 & 57.1 & 89.4 \\
\quad w/o pair term & 53.4 & 70.1 & 83.0 & \best{91.3} & \bs{90.0}{7.2} & 50.0 & 47.0 & 47.8 & 61.9 & 89.8 \\
\quad w/o set term & 59.3 & 78.7 & 83.0 & 90.7 & \bs{90.0}{7.2} & 50.8 & 45.5 & 46.9 & 61.9 & 89.8 \\
\quad w/o $\Delta p$ & 41.3 & 26.1 & 78.3 & 89.3 & \ms{88.0}{10.6} & 47.5 & 47.9 & 47.8 & 54.8 & 89.2 \\
\quad w/o forecasts & 38.1 & 29.0 & 79.4 & 89.3 & \ms{87.3}{11.0} & 46.7 & \best{51.5} & 50.2 & 54.8 & 89.2 \\
\bottomrule
\end{tabular*}
\end{table*}

\paragraph{Replanning and recovery.}
On Cube, replanning turned one miss into a success and two successes into misses relative to a single choice, giving 135 completions by step 30 (Tables~\ref{tab:control} and~\ref{tab:ablation}). Rank-JEPA preserved 32 of the 36 Direct successes lost to goal distance. It led distance by 25.3 points $[16.7,34.7]$ and Direct by 6.0 $[-1.3,12.7]$. Gains over Direct varied by fit ($-1$, $+1$, $+9$ trials).

On TwoRoom, one choice added 11 successes and replanning six more. Removing forecasts raised the count from 883 to 886 of 900. On FourRoom, both scorers completed 145 of 150 trials. 

\paragraph{Comparison with JEPA planners.}
Table~\ref{tab:control} includes planners with different training budgets. We cite LeWM and H-JEPA on Cube and FourRoom~\citep[Fig.~6]{zhang2026hjepa} and the two-MLP WARP-JEPA~\citep[Table~1]{li2026warp}. Its Transformer--MLP variant reaches 100\% on FourRoom. We trained TwoRoom H-JEPA and WARP-JEPA over frozen LeWM~\citep{maes2026lewm}. We trained WARP-JEPA for 3,311 updates (635,649 windows) versus 30,000 in the paper. INTACT Guarded used released checkpoints on Cube and TwoRoom and a local FourRoom port. Rank-JEPA used additional simulator branches.

\paragraph{Training and uncertainty.}
Cube used 1,773,800 windows and one branch point near pickup per training episode (9,800 groups, eight actions and two lifts). Each Cube head trained for three epochs (AdamW, batch 128, learning rate $10^{-3}$). TwoRoom used 7,755 policy episodes and 131,083 groups from 1,950 other episodes. On FourRoom, fewer than 1.3\% of 28,672 groups from 2,048 trajectories had unequal success rates.

For paired 95\% intervals we resampled starts, TwoRoom episodes or LIBERO tasks within suites 20,000 times, keeping fits and checkpoints together. We compared scorers on the public Cube starts during development. Intervals condition on the selected models.

\subsection{What Does the Scorer Use?}
Table~\ref{tab:components} compares four training targets. Absolute regresses each $y_i$ independently. Proposal only regresses $y_i-y_0$ with squared error. All pairs uses Eq.~\eqref{eq:fit}. Set + pair scores each continuation separately. We use set + pair on Cube and all pairs on the other tasks.

\paragraph{Prediction differences.}
On Cube, removing $\Delta p_i$ keeps the proposal forecast and command differences. With set training, accuracy fell by 21.2 points $[9.5,33.9]$ on conflicts and 51.7 $[43.2,59.4]$ on flips. With all pairs, removing $\Delta p_i$ also reduced accuracy on flips, from 74.4\% to 42.9\%. Absolute regression led on this subset.

An exploratory split isolates the decision to replace $A_0$. Among 264 pairs where the proposal and an alternative had different outcomes, Rank-JEPA ranked 232 correctly, versus 150 for distance, 191 for Absolute and 216 without $\Delta p_i$. The gain from $\Delta p_i$ was 6.1 points $[2.7,9.8]$.

\paragraph{From rankings to actions.}
Adding $\Delta p_i$ corrected a net 63 comparisons across all 1,274 pairs. Of these, 54 came from 131 sets with the same first choice. In the other 19, the outcome changed eight times, with five gains and three losses. Replanning left three extra completions.

\begin{table*}[!t]
\centering
\begin{minipage}{.98\linewidth}\centering\small
\caption{\textbf{Language-conditioned control on LIBERO} (\%, mean $\pm$ SD over three fits). All methods use the same 50 starts per task. The first five rows are local language adaptations. The bottom rows give gains over Direct (points) and paired 95\% intervals.}
\label{tab:lib}
\begin{tabular*}{\linewidth}{@{\extracolsep{\fill}}lrrrrr@{}}
\toprule
Method & Spatial & Object & Goal & Long & Mean \\
\midrule
LeWM-Lang & \ms{95.13}{0.92} & \ms{94.33}{1.81} & \ms{93.33}{1.10} & \bs{85.40}{0.53} & \ms{92.05}{0.78} \\
H-JEPA-Lang & \ms{96.20}{0.87} & \ms{93.47}{3.56} & \ms{92.13}{1.62} & \ms{84.73}{2.05} & \ms{91.63}{1.82} \\
WARP-JEPA-Lang (upper) & \ms{95.20}{1.83} & \ms{93.07}{3.50} & \ms{92.13}{2.39} & \ms{83.33}{1.72} & \ms{90.93}{1.94} \\
INTACT-Lang Direct & \ms{92.53}{3.87} & \ms{91.13}{3.60} & \ms{90.20}{2.46} & \ms{80.40}{1.91} & \ms{88.57}{0.25} \\
INTACT-Lang Guarded & \ms{92.33}{2.58} & \ms{89.07}{1.62} & \ms{89.60}{2.23} & \ms{81.53}{2.54} & \ms{88.13}{0.44} \\
\midrule
Direct & \bs{96.53}{0.90} & \ms{91.13}{3.25} & \ms{93.80}{1.04} & \ms{85.27}{1.14} & \ms{91.68}{1.53} \\
Rank-JEPA & \ms{95.87}{0.50} & \bs{95.07}{2.70} & \bs{94.13}{1.62} & \ms{85.20}{2.31} & \bs{92.57}{1.67} \\
\midrule
$\Delta$ vs.\ Direct & $-0.67$ & $+3.93$ & $+0.33$ & $-0.07$ & $+0.88$\\
\scriptsize 95\% interval & \scriptsize $[-1.87,0.27]$ & \scriptsize $[1.47,6.53]$ & \scriptsize $[-1.53,1.87]$ & \scriptsize $[-2.87,3.13]$ & \scriptsize $[-0.20,2.00]$\\
\bottomrule
\end{tabular*}

\end{minipage}
\end{table*}

\paragraph{Matching commands to forecasts.}
With the scorer fixed, we gave each alternative another action's forecast. Averaging over all 1,854 such permutations reduced Top-1 from 90.7\% to 67.2\%. Retraining without forecasts restored 89.3\%. The trained scorer relied on the correspondence, although commands alone supported a strong alternative.

\begin{figure*}[!t]
\centering\figfile{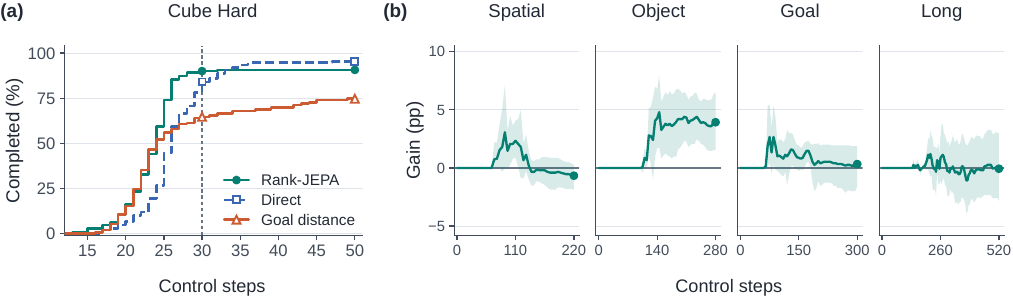}
\caption{\textbf{Success over time.} (a) On Cube Hard, the vertical line marks step 30. By step 50 Direct completes 17 more trials and Rank-JEPA one. (b) For each LIBERO suite we plot the success rate of Rank-JEPA minus that of Direct in percentage points. Bands show pointwise 95\% intervals over tasks. The final differences match Table~\ref{tab:lib}.}
\label{fig:libero}
\end{figure*}

\paragraph{Supervision.}
Set training improved Pair over all-pair regression by 8.3 points $[4.2,12.9]$ and closed-loop success by 2.0 $[-1.3,5.3]$. Removing the logistic pair term cost 17 correct conflict comparisons (9.0 points $[3.5,15.3]$). It changed 11 first choices but only one first outcome. Removing either term alone left 135 closed-loop successes.

Independently swapping each action's two lift outcomes with probability $1/2$ preserved $y_i$. Only 1,195 of 29,400 groups changed after accounting for global swaps. The original labels gave ten more correct conflict comparisons, 20 more on flips and one extra completion. This tests sensitivity to lift identity, which cancels in Eq.~\eqref{eq:fit}.

\subsection{Language Goals and Time Budgets}
\paragraph{LIBERO.}
In Figure~\ref{fig:manip}, only $A_5$ scored above the proposal. Changing five commands let the same policy finish. Table~\ref{tab:lib} tests replanning on 40 tasks~\citep{liu2023libero}.

All methods used the same views, proprioception, instructions and demonstrations (1,525 training and 168 validation). The suites allow 220, 280, 300 and 520 steps, respectively. Direct trained for 32,000 updates followed by 6,000 with history.

LeWM-Lang ranks eight proposals by predicted distance to a language goal after 20 steps. H-JEPA-Lang scores them against a ten-step waypoint from a two-stage plan. WARP-JEPA-Lang replaces upper-level search with a learned proposal. These adaptations share the Direct policy with Rank-JEPA. INTACT-Lang learns its own action head. Rank-JEPA also observes simulator outcomes during training.

\paragraph{Which actions should the scorer compare?}
We train on 480 groups of four actions per fit (100 AdamW updates, batch 48, learning rate $10^{-3}$). We hold out one trajectory per task and fit, execute eight candidates at each of four decision points and let Direct continue. 

All eight actions succeed in 405 sets and all fail in 33. Only the remaining 42 sets, drawn from 19 tasks, can separate scoring rules by task completion. Direct succeeds in 431 sets. Choosing with hindsight could raise this to 447.

With all pairs, the scorer ranks 66 of 120 comparisons involving $A_0$ correctly, up from 61 with proposal-only training. It gains just one of 332 comparisons between alternatives. All pairs and set + pair each get 215 of 452 pairs right, yet the former selects four more successful actions (28 vs.\ 24 of 42). The two scorers choose different actions in 194 sets. Just six switches change the outcome, five in favor of all pairs and one in favor of set training.

\paragraph{Do forecasts help on LIBERO?}
For the all-pairs model, removing $\Delta p_i$ reduces successful choices from 28 to 25 on the mixed sets. Removing both forecasts gives 26 successes. The latter scorer ranks 232 pairs correctly, 17 more than the full model. It switches away from $A_0$ in 27 of 42 sets, rescuing seven failures at the cost of seven new ones. With forecasts, the scorer switches in 19 sets, rescuing five failures and losing three successes. Its net gain comes from preserving more good proposals.

\begin{table}[!t]
\centering\small\setlength{\tabcolsep}{1.9pt}
\caption{\textbf{LIBERO supervision.} Each row covers the same 6,000 trials. W/L counts gains and losses against Direct. Success is the mean $\pm$ SD over three fits (\%).}
\label{tab:labels}
\begin{tabular*}{\linewidth}{@{\extracolsep{\fill}}lrrr@{}}
\toprule
Training target & W/L & Net & Success\\
\midrule
Absolute & 301/260 & $+41$ & \ms{92.37}{0.96}\\
Proposal only & 287/258 & $+29$ & \ms{92.17}{1.31}\\
Set + pair & 272/265 & $+7$ & \ms{91.80}{1.69}\\
\midrule
All pairs, feedback & 290/253 & $+37$ & \ms{92.30}{0.87}\\
All pairs, replay & 292/239 & \best{+53} & \bs{92.57}{1.67}\\
\bottomrule
\end{tabular*}
\end{table}

\paragraph{What changes under feedback?}
In Table~\ref{tab:labels} we replace two replayed suffixes with a single Direct continuation that observes each successor. The number of recoveries changes little (292 to 290), but the scorer loses 14 more Direct successes. Replay gains 16 completions overall. This comparison also changes the number of rollouts per action.

\paragraph{Where improvements persist.}
Rank-JEPA completed 5,554 of 6,000 trials, compared with 5,501 for Direct and 5,542 for Absolute. Gains over Direct were 17, 21 and 15 trials across fits. On Object, nine of ten tasks improved. Recovering 96 failures and losing 37 successes produced a net gain of 59. The other three suites lost six in aggregate. Rank-JEPA led LeWM-Lang by 31 trials overall, with gains of 22 and 21 in two fits and a loss of 12 in the third. The gain over Absolute was 0.20 points $[-0.58,1.07]$. On Spatial, a lead of 35 trials at step 110 became a deficit of ten by the deadline (Figure~\ref{fig:libero}b).

\paragraph{Time to recover.}
At 50 steps, Rank-JEPA still led distance by 16.0 points $[8.0,24.0]$ on Cube (136 vs.\ 112). Direct reached 143 completions, overtaking Rank-JEPA by 4.7 points $[-2.0,11.3]$ (Figure~\ref{fig:libero}a). Direct eventually completed 11 of the 16 trials that Rank-JEPA had rescued at step 30.

The fixed branches show what changes with the deadline. Of the 1,274 pairs with one success at step 30, both actions ultimately succeeded in 818. Rank-JEPA favored the faster action in 783 (95.7\%). It ranked 277 of the other 456 correctly. Another 127 pairs first differed after step 30, with just 18 correct. Across all 583 pairs at step 50, Rank-JEPA ranked 295 correctly (50.6\%), versus 145 for distance (24.9\%).

At step 50, all-pair regression ranked 332 of 583 pairs correctly, 37 more than set training. Both completed 136 trials.

\section{Discussion and Limitations}

\paragraph{What prediction contributes.}
A grasp can end near the goal because the hand reaches the right position even when the object stays behind. The endpoint test separates two sources of error. Substituting measured endpoints corrects most H-JEPA conflicts, so better forecasting could help there. For Base JEPA and INTACT many errors survive the substitution. In those cases the distance to the goal still favors the miss. Rank-JEPA learns how a change in the predicted state, together with the command that produced it, affects the chance of completing the task.

\paragraph{Where the remaining choices go wrong.}
The LIBERO branches separate two decisions. First, which alternative is best? Second, should it replace the proposal? In 16 sets, $A_0$ fails and at least one alternative succeeds. Rank-JEPA places a successful action first among the seven alternatives in six of them and executes it in five. Even accepting the highest-ranked alternative every time would recover only one more of these failures. In the other ten, the scorer would still choose a failure. Training should therefore distinguish plausible alternatives when the proposal is likely to fail.

\paragraph{Scope of the evidence.}
A branch measures success under a particular continuation and deadline. On Cube, the scorer favors grasps that succeed quickly. Given another 20 steps, Direct often recovers from a miss. On LIBERO, Object accounts for the aggregate gain, and only 42 held-out sets distinguish actions by success. These sets share trajectories, so small differences in their counts warrant caution. All experiments use simulation. Our scorer requires additional rollouts from restored states, and we compared designs on the public Cube starts.

\paragraph{Future work.}
We would sample more decision points where at least two alternatives have different outcomes, then compare them under several feedback continuations with the same remaining budget. Holding the number of rollouts fixed would isolate the effect of feedback. The decisive test is whether the best alternative succeeds more often without increasing the number of successful proposals the scorer discards.

The distinction matters for evaluating predictive models. Endpoint error asks whether a forecast matches its own outcome. Ranking asks which action will succeed. A controller benefits only when a corrected comparison changes the action it executes and the new action changes the outcome. Reporting all three reveals where better predictions improve control.

\clearpage
\interlinepenalty=10000
\setlength{\bibsep}{1.9pt plus 0.8pt minus 0.9pt}
\fontsize{9.8pt}{11.25pt}\selectfont
\bibliography{references}
\bibliographystyle{icml2026}
\end{document}